\documentclass{article}

\usepackage[dblblindworkshop, final]{neurips_2026}
\workshoptitle{Neural Network Artifacts as a New Data Modality}

\usepackage[utf8]{inputenc}
\usepackage[T1]{fontenc}
\usepackage{hyperref}
\usepackage{url}
\usepackage{booktabs}
\usepackage{amsfonts}
\usepackage{amsmath}
\usepackage{nicefrac}
\usepackage[expansion=false]{microtype}
\usepackage{graphicx}
\usepackage[most]{tcolorbox}
\newtcolorbox{genbox}[1]{breakable, enhanced, sharp corners, boxrule=0.4pt,
  colback=white, colframe=black!45, colbacktitle=black!7, coltitle=black,
  fonttitle=\bfseries\footnotesize, fontupper=\footnotesize, title={#1},
  left=5pt, right=5pt, top=4pt, bottom=4pt, toptitle=2pt, bottomtitle=2pt}
\newcommand{\elide}{{\color{black!45}[\dots]}}
\newcommand{\arm}[1]{\smallskip\noindent\textbf{#1}\ }
\usepackage{xcolor}

\graphicspath{{figures/}}

\newcommand{\Smath}{S_{\mathrm{math}}}
\newcommand{\Scode}{S_{\mathrm{code}}}
\newcommand{\Slogic}{S_{\mathrm{logic}}}
\newcommand{\Spooled}{S_{\mathrm{pooled}}}
\newcommand{\Scombo}{S_{\mathrm{combo}}}
\newcommand{\Riso}{R_{\mathrm{iso}}}

\title{Three Domains, One Direction: Reasoning-Calibration Steering Transfers Across Domains}

\author{%
  Yung-Hsuan Yang\thanks{Equal contribution.} \\
  Minerva University \\
  \texttt{yung-hsuan@uni.minerva.edu} \\
  \And
  Wenyu Wang\footnotemark[1] \\
  Columbia University \\
  \texttt{ww2780@columbia.edu} \\
  \And
  Justin Tandon \\
  Independent Researcher \\
  \texttt{justintandon@gmail.com} \\
  \And
  Akhilesh Bitla \\
  Independent Researcher \\
  \texttt{akhilesh.bitla@utexas.edu} \\
  \And
  Kevin Zhu \\
  Algoverse AI Research \\
  \texttt{kevin@algoverseacademy.com} \\
  \And
  Madhur Panwar \\
  EPFL \\
  \texttt{mdrpanwar@gmail.com} \\
  \And
  Anusha Mujumdar \\
  Independent Researcher \\
  \texttt{anushamujumdar@outlook.com} \\
}

\begin{document}

\maketitle

\begin{abstract}
Activation steering modifies model behavior at inference time using directions extracted from internal representations. For reasoning calibration, vectors extracted from one domain can transfer to others, but the geometric basis of this transfer, its dependence on the model, and the benefits of pooling extraction data across domains remain insufficiently characterized. We study these questions using Steerable Reasoning Calibration (SEAL; \citealt{chen2025seal}). We compare vectors extracted independently from mathematics, code, and logic with a vector extracted from pooled activations and a combined vector formed by averaging normalized domain directions. We evaluate all five vectors on MATH-500, APPS, and LogiQA2 using DeepSeek-R1-Distill-Qwen-1.5B and 7B. A single pooled vector supports calibration across mathematics, code, and logic. Relative to the unsteered baseline, pooled steering improves MATH-500 accuracy by 14.2 and 4.8 percentage points while reducing mean generated tokens by 34.2\% and 20.0\% on the two models, respectively. On the 1.5B model, we detect no accuracy difference between the pooled vector and the domain-specific vectors on any benchmark. Geometric analysis supports a shared component across domains: on the 1.5B model, the leading singular component accounts for 87.0\% of the domain vectors' squared singular-value mass, and the pooled and combined vectors have a cosine similarity of 0.981. Similar alignment recurs at 7B. We treat the vectors as data, and the geometry of the set is consistent with how the vectors behave.
A norm-matched random direction does not reproduce the effect. These findings support pooled extraction as an effective alternative to separate domain-specific calibration vectors across the evaluated reasoning domains in the two Qwen distillations. Code, vectors, and per-problem outcomes are available at \url{https://github.com/esther119/cross-domain-reasoning-steering-neurips}.
\end{abstract}

\section{Introduction}

Reasoning models often continue reflecting, revising, and verifying after they have a viable
solution. This overthinking increases inference cost and can reduce accuracy by delaying or
preventing a final answer \citep{chen2024overthinking,sui2025survey}. Prior work addresses the
problem through token budgets \citep{han2025tokenbudget}, early stopping
\citep{sun2025stopwhenenough,liu2025answerconvergence}, concise chain-of-thought prompting
\citep{nayab2024concise,xu2025chainofdraft}, and activation steering
\citep{chen2025seal,eisenstadt2025overclocking,nguyen2026atlas}. Activation steering is
appealing because it can shorten reasoning without retraining the model.

SEAL introduced a training-free intervention that extracts a reasoning-calibration vector and
applies it at a single model layer during generation \citep{chen2025seal}. Like related
activation-steering methods, SEAL constructs vectors from domain-matched reasoning traces. This
practice implicitly treats mathematical, coding, and logical reasoning as requiring different
calibration directions. However, prior work has not tested whether this domain separation is
necessary. SEAL introduced the calibration method; our work tests the domain structure of the
direction it extracts.

A steering vector is a small artifact of the model that produced it: a single direction in the
residual stream, distilled from thousands of internal activations, that carries a behavioral
effect and can be stored, compared, merged, and applied to the model independently of any
prompt. That makes a family of steering vectors a dataset in its own right. We take this view
and study reasoning-calibration vectors as a population. We extract five (three domain-specific,
a pooled, and a combined general vector) at two model scales, characterize their geometry with
cosine similarity, singular-value decomposition, and span projection against a random null, and
then test whether that geometry predicts what the vectors do when applied. The two general
vectors also probe a synthesis question: whether merging the underlying activations before
extraction and merging the finished vectors after extraction yield the same artifact.

We expected domain-specific vectors to perform best on their source benchmarks, with a
general vector trading some specialized benefit for broader transfer. Instead, the vectors are nearly aligned, and we detect no difference between a general vector and domain-specific vectors on the evaluated domains. As
Figure~\ref{fig:geometry} illustrates, vectors extracted from mathematics, code, and logic
recover nearly the same direction, with 87.0\% of their squared variation along a single axis,
and the same structure reappears at 7B in a residual stream extracted independently and more
than twice as wide. The behavior is consistent with this: at 1.5B all ten pairwise comparisons among
the learned vectors are non-significant on every benchmark, while a magnitude-matched random
direction lengthens responses without gaining accuracy. The geometry gives a reason to expect no domain specialization: vectors this aligned should behave alike, and at 1.5B they do not differ detectably. Beyond the practical implication for SEAL-style methods, this
suggests reasoning calibration is represented as a single shared direction rather than as
separate domain-specific mechanisms.

Our contributions are:
\begin{itemize}
  \item \textbf{Reasoning-calibration vectors are nearly rank one, and the structure is
    consistent across the two scales we test.} Vectors extracted from three domains share one
    dominant direction at both 1.5B and 7B, well outside what dimensionality alone produces,
    and the pooled vector lies almost entirely inside the span of the domain vectors.
  \item \textbf{Two merging routes yield nearly the same vector.} Pooling activations before
    extraction and averaging finished vectors after it produce vectors with cosine 0.981 at
    1.5B and 0.988 at 7B, even though they weight the domains differently.
  \item \textbf{The geometry is consistent with the behavior: we detect no difference between a general vector and domain-specific vectors.}
    Domain-specific, pooled, and combined vectors produce statistically indistinguishable accuracy and similar token reduction across all three benchmarks at 1.5B. The paired 95\% intervals for the pooled-minus-math difference exclude differences larger than 2.9, 3.0 and 3.1 points on MATH-500, APPS and LogiQA2, so we find no evidence that separate per-domain extraction helps at this operating point.
  \item \textbf{The learned direction, rather than intervention magnitude alone, carries the
    effect.} A single norm-matched isotropic random direction produces no significant accuracy gain
    and, at 1.5B, lengthens generations on all three benchmarks instead of shortening them
    (five of the six benchmark--scale cells overall).
\end{itemize}

\section{Background}

Reasoning models generate explicit chains of thought containing solution steps, reflection, and
verification. Excessive reflection can lengthen generation without improving the answer and is
associated with some reasoning failures \citep{chen2024overthinking,chen2025seal}. This
motivates reasoning calibration: adjusting how much the model deliberates and when it proceeds
with a solution.

\subsection{Activation steering}

A transformer's residual stream is the sequence of hidden representations passed between its
layers. Activation steering modifies these representations during inference to influence model
behavior without retraining. A steering vector is a fixed direction $S$ added to a
residual-stream state $h_t$ while the model generates token $t$:
\begin{equation}
  h'_t = h_t + \alpha S,
\end{equation}
where $h'_t$ is the modified state and $\alpha$ controls the direction and strength of the
intervention.

Contrastive steering methods estimate $S$ from activations associated with opposing behaviors.
ActAdd constructs directions from differences between contrastive prompts
\citep{turner2023actadd}, while CAA averages activation differences across many contrastive
prompt pairs \citep{rimsky2024caa}. Both rely on the same intuition: if two behaviors are
separated in activation space, moving the model along their difference can shift generation
from one behavior toward the other.

\subsection{SEAL reasoning calibration}
\label{sec:seal}

SEAL applies contrastive activation steering to reasoning traces. It divides the content inside
the model's \texttt{<think>} block at paragraph boundaries, marked by \texttt{\textbackslash
n\textbackslash n}, and categorizes each resulting thought as one of three types:
\begin{samepage}
\begin{itemize}
  \item \textbf{Execution thoughts} directly advance the current solution, such as performing a
    calculation or implementing a planned step.
  \item \textbf{Reflection thoughts} evaluate, question, or reconsider the model's preceding
    reasoning.
  \item \textbf{Transition thoughts} change the current approach or move between stages of the
    solution.
\end{itemize}
\end{samepage}

At each paragraph boundary, SEAL records the model's residual-stream activation. It contrasts
activations from reflection and transition thoughts, which represent ``keep thinking'' states,
with activations from execution thoughts, which represent ``proceed with the solution'' states.
Under the implementation's sign convention,
\begin{equation}
  S = \mathrm{mean}(H_{\mathrm{execution}}) - \mathrm{mean}(H_{\mathrm{reflection}} \cup H_{\mathrm{transition}}).
  \label{eq:seal}
\end{equation}
SEAL applies this vector with $\alpha = 1$, so the resulting intervention shifts the residual
stream toward execution-associated activations. In plain terms, SEAL identifies a direction
separating continued deliberation from execution and pushes generation toward execution. The
method produces shorter reasoning traces while maintaining or improving accuracy in its
reported evaluations.

SEAL extracts its calibration vector from domain-matched reasoning traces. Whether this
source-domain choice produces meaningfully different vectors, or whether the same calibration
direction is shared across reasoning domains, remains untested.

\subsection{Generalization of steering vectors}
\label{sec:related}

Whether a steering vector survives a change of setting has been studied directly.
\citet{tan2024analysing} evaluate contrastive steering vectors on more than a hundred behavior
datasets across several models, and find that steerability is highly variable across inputs
in-distribution and that vectors for several concepts are brittle to reasonable prompt changes
out of distribution. \citet{nguyen2026cotfaithfulness} study steering for chain-of-thought
faithfulness across cue types, datasets, and vector-construction methods, and report
substantial transfer in the settings where steering is effective at all. Both lines of work
ask whether a vector built for one behavior keeps working on new inputs for that behavior. We
ask a complementary question about the vector itself: whether vectors extracted for the same
behavior from different reasoning domains are different vectors at all, and, because they are
not, whether one of them can serve all three domains. Methodologically, this shifts the object
of study from the model's outputs to the extracted artifact: we measure the vectors' geometry
first, as one would characterize any dataset, and treat the behavioral evaluation as a test of
what that geometry predicts.

\section{Methods}

\begin{figure}[tbp]
  \centering
  \includegraphics[width=0.88\textwidth]{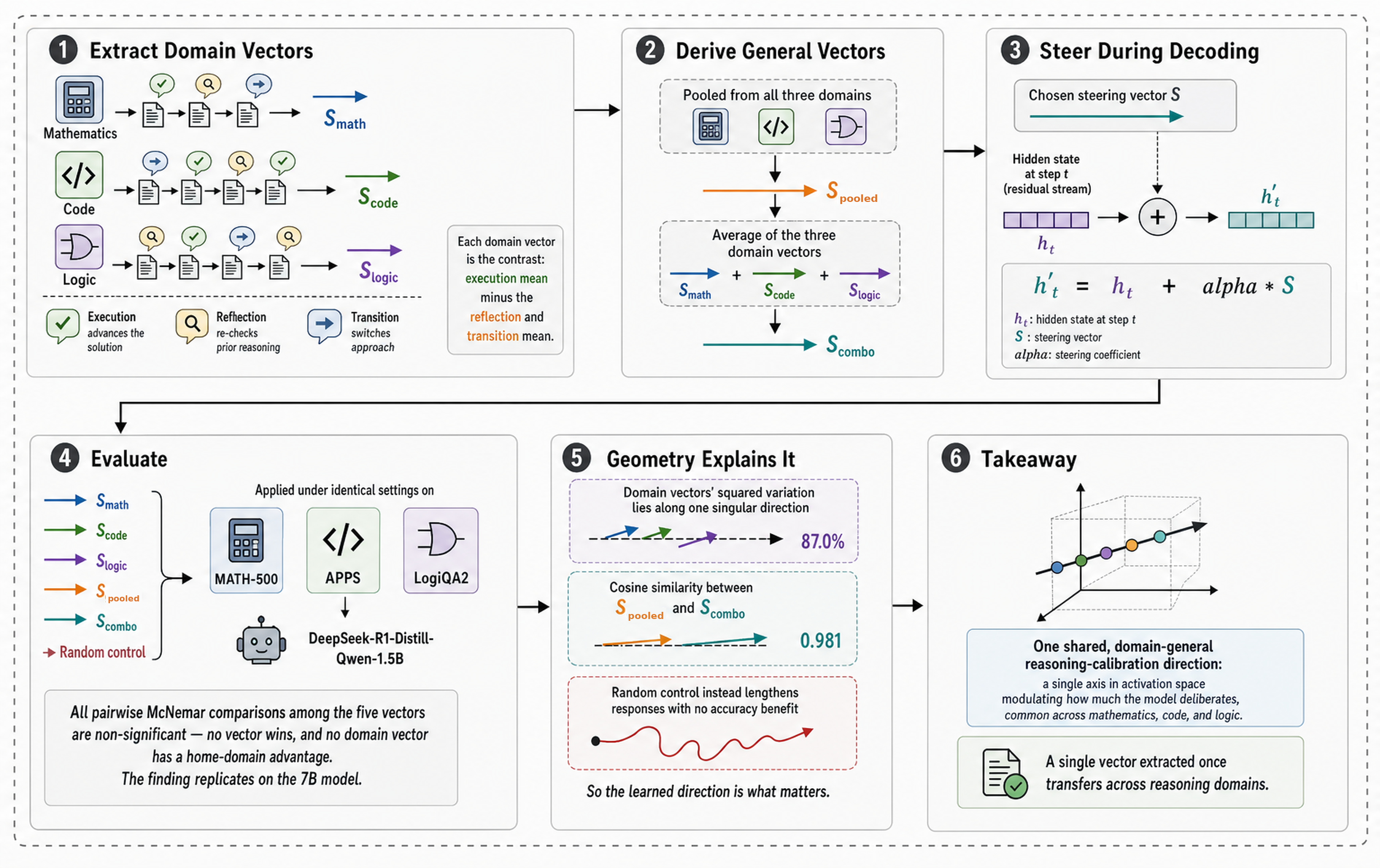}
  \caption{Method overview. Boundary activations inside \texttt{<think>} are tagged reflection,
    transition, or execution and contrasted (Eq.~\ref{eq:seal}); only the source corpus varies
    across the three domain vectors. $\Spooled$ pools the corpora before the contrast,
    $\Scombo$ averages the finished vectors (Eq.~\ref{eq:combo}).}
  \label{fig:pipeline}
\end{figure}

Our design holds the SEAL extraction and intervention settings of Section~\ref{sec:seal} constant
and varies only the reasoning domain represented in the extraction data, isolating source-domain
composition as the experimental variable. Figure~\ref{fig:pipeline} summarizes the pipeline.

\subsection{Domain-specific and domain-general vectors}
\label{sec:vectors}

We construct five calibration vectors using the extraction rule of Section~\ref{sec:seal},
applied to different source corpora. Hidden states at double-newline boundaries within
reasoning traces are categorized as reflection, transition, or execution using SEAL's keyword
taxonomy.

\begin{samepage}
Three domain-specific vectors are extracted independently:
\begin{itemize}
  \item $\Smath$, from MATH training traces \citep{hendrycks2021math};
  \item $\Scode$, from APPS training traces \citep{hendrycks2021apps};
  \item $\Slogic$, from LogiQA2 traces \citep{liu2023logiqa2}.
\end{itemize}
\end{samepage}

Each domain corpus contains 500 correct and 500 incorrect reasoning traces. Including both
correct and incorrect traces reduces the likelihood that the extracted direction represents
answer correctness rather than reasoning behavior. A trace that never closes its
\texttt{<think>} block has stated no answer and is counted as incorrect.

We construct two domain-general vectors, which differ in where the three domains are merged:
before the means are taken, or after.

\paragraph{Pooled vector.}
$\Spooled$ is extracted from a single collection containing boundary activations from all three
domains, so it combines the underlying activation data before vector extraction: the two means
of Equation~\ref{eq:seal} are taken once over the union of the three corpora rather than
per-domain. Because each mean runs over a pooled denominator, a domain's influence is
proportional to the number of boundary activations it contributes, and those counts are a
property of the corpora rather than a design choice. At 1.5B, APPS supplies 63\% of the
``keep thinking'' activations and MATH 31\%, while LogiQA2, whose traces are much shorter,
supplies only 6\%, so $\Spooled$ is weighted toward code.

\paragraph{Combined vector.}
$\Scombo$ combines information after vector extraction. Each domain vector is normalized to unit
length so that every domain has equal directional influence, the three are averaged, and the
result is rescaled to the mean of the source norms $\bar{\nu}$:
\begin{equation}
  \Scombo = \bar{\nu} \cdot
    \frac{\sum_{d} \hat{S}_d}{\bigl\lVert \sum_{d} \hat{S}_d \bigr\rVert},
  \qquad \hat{S}_d = \frac{S_d}{\lVert S_d \rVert},
  \qquad \bar{\nu} = \tfrac{1}{3}\textstyle\sum_{d} \lVert S_d \rVert .
  \label{eq:combo}
\end{equation}
The rescaling does not change the direction, but it is needed for the intervention: $\alpha$ is
fixed at $1$ across conditions, and the unit sum has norm ${\approx}2.8$ against ${\approx}56$
for a domain vector.

This construction limits what a comparison against $\Scombo$ can show. Because $\Scombo$ is an
algebraic function of the three domain vectors, and an average is necessarily closer to its
summands than they are to one another, its agreement with them is partly structural. Comparisons involving $\Scombo$ therefore carry less
evidential weight, and the interchangeability claim rests on $\Spooled$, which is extracted from
the activations directly.

The two constructions coincide only when the domains contribute equal activation counts and equal
norms; here neither holds, so any agreement between them is an empirical result rather than an
algebraic identity.

\subsection{Geometric analysis}
\label{sec:analysis}

We analyze the five vectors geometrically to determine whether they encode distinct
domain-dependent directions. Pairwise cosine similarity, computed between unit-normalized vectors,
measures their directional alignment. Singular-value decomposition of the stacked domain vectors
$[\Smath; \Scode; \Slogic]$, taken at their extracted norms, measures how much of their variation
can be explained by a shared direction; we report the \emph{top-direction share}, the fraction of
squared singular-value mass carried by the first singular direction. To calibrate that quantity we
compare it against three isotropic random vectors of the same dimension, over 2,000 draws.

To test whether pooling recovers anything the domain vectors do not already span, we project
$\Spooled$ onto the span of $\Smath$, $\Scode$, and $\Slogic$ and report the relative residual
norm. Cosine similarity between $\Spooled$ and $\Scombo$
provides the most direct comparison between pooling activation data and combining extracted
vectors.

\subsection{Intervention and evaluation}

The primary experiments use DeepSeek-R1-Distill-Qwen-1.5B and DeepSeek-R1-Distill-Qwen-7B
\citep{guo2025deepseekr1} (hereafter 1.5B and 7B).
Every vector is applied to the residual stream at layer 20 and at all generated positions
except the beginning-of-sequence token, following the intervention of Section~\ref{sec:seal}
with SEAL's default coefficient of $\alpha = 1$. We use greedy decoding, one generation per
problem, and a maximum generation length of 10,000 tokens. These settings remain fixed across
all vector conditions, and the extraction runs that produced the traces used the same 10,000-token
budget.

We evaluate all five vectors on MATH-500, APPS, and LogiQA2. Every
condition receives the same problems in the same order. MATH-500 is evaluated in full; APPS
uses a seed-42 sample of 500 test problems; LogiQA2 uses a seed-42 sample of 500 problems drawn
from the English-only subset of the test split, since LogiQA2 ships its untranslated Chinese
source alongside the English rows.

We measure answer accuracy, average and median generated tokens, and the percentage of
generations that reach the token limit. Accuracy differences are evaluated using exact
two-sided McNemar tests, which account for the paired predictions produced by different vectors
on the same problems.

Finally, an isotropic random vector tests whether the behavior follows from the learned direction
or merely from perturbing activations. It is rescaled to match the magnitude of $\Scombo$ and
applied at the same layer, coefficient, and decoding settings: a similar effect would implicate
magnitude alone, a different or opposing one the orientation of the learned vector.

\section{Results}

Across both model scales, calibration vectors extracted from mathematics, code, and logic
recover the same dominant direction and produce statistically indistinguishable behavior;
contrary to our expectation, no learned vector has a measurable home-domain advantage. We
report the geometry of the vectors first (Section~\ref{sec:geometry}), since it is measured
before any generation is run and suggests what the rest of the section then tests: behavioral
interchangeability (Section~\ref{sec:behavior}), the random-direction control
(Section~\ref{sec:control}), the token-budget test (Section~\ref{sec:budget}), and the 7B
comparison (Section~\ref{sec:scale}).

\subsection{Vector geometry is preserved across scales}
\label{sec:geometry}

\begin{figure}[t]
  \centering
  \includegraphics[width=\textwidth]{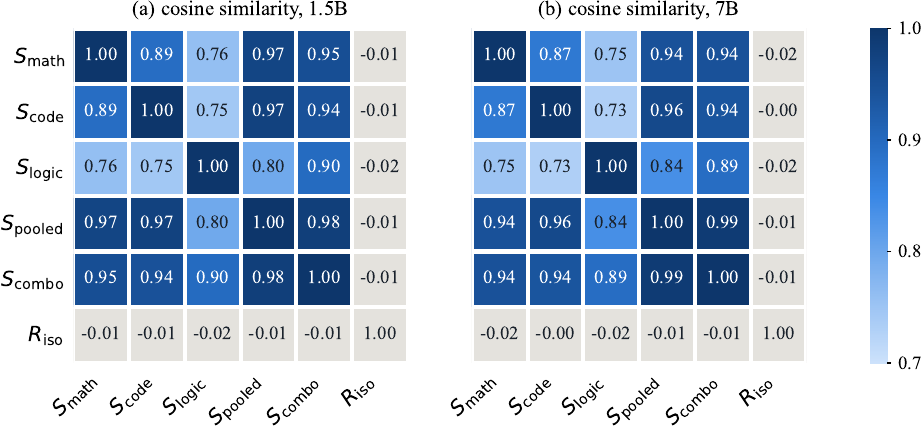}
  \caption{Pairwise cosine similarity at both scales. The 7B family is extracted independently in
    a residual stream 2.3$\times$ wider, so near-identical matrices are the cross-scale result.}
  \label{fig:geometry}
\end{figure}

\begin{figure}[t]
  \centering
  \includegraphics[width=0.46\textwidth]{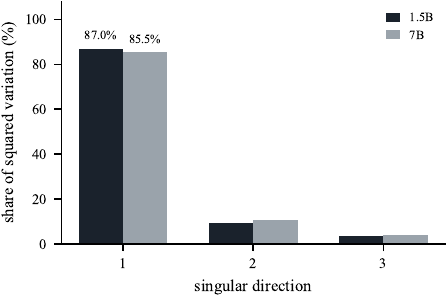}
  \caption{Share of squared variation on each singular direction of $[\Smath; \Scode; \Slogic]$.
    Nearly all of it sits on the first direction at both scales. Computed at the extracted norms.}
  \label{fig:svd}
\end{figure}

The domain vectors recover essentially the same geometry at both scales. The 7B vectors are
extracted independently, from a different model's traces, in a residual stream more than twice as
wide (3,584 against 1,536 dimensions); the geometry is nevertheless nearly unchanged
(Figure~\ref{fig:geometry}). The three pairwise domain cosines differ by at most 0.020 between
scales, and the leading singular direction explains 87.0\% of the domain vectors' squared
variation at 1.5B and 85.3\% at 7B (Figure~\ref{fig:svd}). For reference, three random vectors of the same
dimension place only 35.1\% on their leading direction on average over 2,000 draws and never more
than 37.5\%, so this concentration is far outside what dimensionality
alone produces.

The two aggregation routes recover the same direction at both scales, even though they weight the
domains differently. The cosine between $\Spooled$ and $\Scombo$ is 0.981 at 1.5B and 0.988
at 7B, and $\Spooled$ lies almost entirely inside the span of the three domain vectors (relative
residual norm 0.034 at 1.5B and 0.111 at 7B). The pooled vector tilts toward code at both scales (cosine 0.975 to
$\Scode$ against 0.797 to $\Slogic$ at 1.5B; 0.961 against 0.836 at 7B), reflecting the
count-weighted pool in which APPS supplies 63\% of the boundary activations at 1.5B and 55.7\% at
7B (Section~\ref{sec:vectors}). The tilt is milder at 7B, and correspondingly $\Spooled$ sits
slightly further off the domain span there, though 98.8\% of its direction is still shared with
$\Scombo$. The
random control is nearly orthogonal to every learned vector at both scales, with maximum absolute
cosine 0.021 at 1.5B and 0.018 at 7B over the five learned vectors. Figure~\ref{fig:geometry} shows the full 1.5B cosine matrix
and the singular spectrum behind these summaries.

This geometry makes a behavioral prediction. If the learned vectors point in nearly the same
direction, they should produce nearly the same behavior, and domain specialization should not
emerge. The next two sections test that prediction.

\subsection{Domain-general and domain-specific vectors show no detectable difference}
\label{sec:behavior}

A single general calibration vector preserves the accuracy of vectors extracted separately from
mathematics, code, and logic. As Table~\ref{tab:main} shows, $\Spooled$ performs within noise of
the domain vectors on all three 1.5B benchmarks: 78.6\% on MATH-500 (domain-vector range
76.8--79.0\%), 12.4\% on APPS (13.0--13.8\%, a gap of at most 1.4 points), and 28.8\% on LogiQA2
(28.4--29.8\%).

\begin{table}[htbp]
  \centering
  \caption{Accuracy (\%), $n=500$ per cell, greedy decoding, layer 20, $\alpha = 1$, 10,000-token
    cap. \textbf{Bold} marks the leading steering vector per benchmark, baseline and control
    excluded. No lead is significant (Section~\ref{sec:behavior}), so bold is rank, not a detected difference. The 1.5B LogiQA2 baseline (25.8\%) is near the 25\% chance level and APPS accuracy is 11 to 14\%, so those cells carry little information on their own.}
  \label{tab:main}
  \small
  \begin{tabular}{l rr rr rr}
    \toprule
    & \multicolumn{2}{c}{MATH-500} & \multicolumn{2}{c}{APPS} & \multicolumn{2}{c}{LogiQA2} \\
    \cmidrule(lr){2-3}\cmidrule(lr){4-5}\cmidrule(lr){6-7}
    & acc. & $\Delta$ & acc. & $\Delta$ & acc. & $\Delta$ \\
    \midrule
    \multicolumn{7}{@{}l}{\emph{DeepSeek-R1-Distill-Qwen-1.5B}} \\
    \quad unsteered baseline & 64.4 & --- & 11.2 & --- & 25.8 & --- \\
    \quad $\Smath$    & 78.4 & $+14.0$ & 13.0 & $+1.8$ & 28.6 & $+2.8$ \\
    \quad $\Scode$    & 76.8 & $+12.4$ & \textbf{13.8} & $\mathbf{+2.6}$ & \textbf{29.8} & $\mathbf{+4.0}$ \\
    \quad $\Slogic$   & 79.0 & $+14.6$ & 13.4 & $+2.2$ & 28.4 & $+2.6$ \\
    \quad $\Spooled$ & 78.6 & $+14.2$ & 12.4 & $+1.2$ & 28.8 & $+3.0$ \\
    \quad $\Scombo$   & \textbf{79.4} & $\mathbf{+15.0}$ & 13.2 & $+2.0$ & 28.4 & $+2.6$ \\
    \quad $\Riso$ (control) & 62.0 & $-2.4$ & 7.8 & $-3.4$ & 22.2 & $-3.6$ \\
    \addlinespace
    \multicolumn{7}{@{}l}{\emph{DeepSeek-R1-Distill-Qwen-7B}} \\
    \quad unsteered baseline & 84.4 & --- & 28.4 & --- & 49.0 & --- \\
    \quad $\Smath$    & 87.8 & $+3.4$ & 32.8 & $+4.4$ & \textbf{53.0} & $\mathbf{+4.0}$ \\
    \quad $\Scode$    & 89.2 & $+4.8$ & 33.0 & $+4.6$ & 52.2 & $+3.2$ \\
    \quad $\Slogic$   & 87.6 & $+3.2$ & 32.6 & $+4.2$ & 47.6 & $-1.4$ \\
    \quad $\Spooled$ & 89.2 & $+4.8$ & \textbf{33.6} & $\mathbf{+5.2}$ & 51.8 & $+2.8$ \\
    \quad $\Scombo$   & \textbf{89.6} & $\mathbf{+5.2}$ & 30.2 & $+1.8$ & 52.4 & $+3.4$ \\
    \quad $\Riso$ (control) & 86.2 & $+1.8$ & 29.6 & $+1.2$ & 48.6 & $-0.4$ \\
    \bottomrule
  \end{tabular}
\end{table}

The differences among learned vectors are not statistically distinguishable at our sample size.
Across the ten learned-vector pairings on each benchmark, every exact two-sided McNemar test is
non-significant: $p \ge 0.15$ on MATH-500, $p \ge 0.39$ on APPS and $p \ge 0.46$ on LogiQA2. The
maximum accuracy spread is 2.6 points on MATH-500 and 1.4 points on both APPS and LogiQA2. The
paired 95\% confidence interval for the $\Spooled - \Smath$ difference is $[-2.5, +2.9]$ points on
MATH-500, $[-3.0, +1.8]$ on APPS and $[-2.7, +3.1]$ on LogiQA2. These intervals
exclude differences larger than 2.9 points on MATH-500, 3.0 on APPS and 3.1 on LogiQA2.

Domain matching provides no consistent advantage: the learned vectors perform almost
identically on every benchmark. The nominal leader changes from benchmark to benchmark
($\Scombo$ on MATH-500, $\Scode$ on both APPS and LogiQA2), only the code vector leads at home (APPS) while the math and logic vectors do not lead theirs, and almost no separation lies behind these ranks: $\Scode$'s APPS lead over
$\Smath$ is 4 problems out of 500 and non-significant. The expected specialist--generalist
trade-off therefore does not appear: at this operating point the pooled vector replaces
separate per-domain extraction without a measurable loss, and $\Scombo$ shows that a fixed
linear combination of existing domain vectors suffices as well.

\begin{figure}[tbp]
  \centering
  \includegraphics[width=\textwidth]{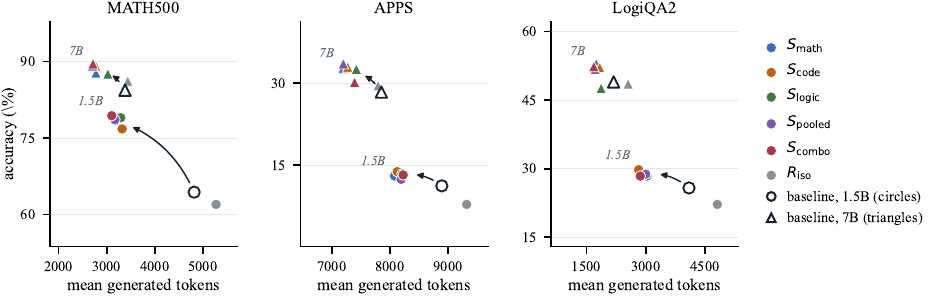}
  \caption{Accuracy and length improve together. Each point is one arm; marker shape gives the
    scale and the open marker is that scale's baseline. The arrow runs from the baseline to the
    center of the learned cluster --- up and to the left, so accuracy and brevity move together.
    The learned vectors cluster tightly; $\Riso$ sits apart, longer and less accurate.}
  \label{fig:tradeoff}
\end{figure}

Replacing the domain vectors with the pooled vector shows no loss in token efficiency either
(Table~\ref{tab:tokens}).
At 1.5B every learned vector
shortens generations on every benchmark, and $\Spooled$ produces the largest MATH-500 reduction of
any singly-extracted vector ($-34.2\%$, against $-31.1\%$ to $-33.9\%$ for the domain vectors); on
APPS and LogiQA2 its reduction sits inside the domain-vector range ($-7.7\%$ to $-9.2\%$ and
$-26.1\%$ to $-31.1\%$ respectively, against its own $-7.9\%$ and $-26.7\%$). Truncation moves the same way: on MATH-500, the fraction of generations reaching the 10,000-token cap falls from 33.0\% to 12.2--14.4\%. The pattern holds at 7B with
smaller margins, from $-5.5\%$ to $-22.9\%$. The random control moves
in the opposite direction on five of the six benchmark--scale cells, lengthening generations by up
to $17.5\%$, so the shortening is a property of the learned direction rather than of perturbing the
residual stream. Accuracy and token count therefore improve together: the intervention is not
trading one against the other (Figure~\ref{fig:tradeoff}).

\begin{table}[tbp]
  \centering
  \caption{Mean generated tokens and change against the baseline on the same problems.
    \textbf{Bold} marks the largest reduction per benchmark and scale, baseline and control
    excluded. Every learned vector shortens generations; the control lengthens them on five of six
    cells.}
  \label{tab:tokens}
  \small
  \begin{tabular}{l rr rr rr}
    \toprule
    & \multicolumn{2}{c}{MATH-500} & \multicolumn{2}{c}{APPS} & \multicolumn{2}{c}{LogiQA2} \\
    \cmidrule(lr){2-3}\cmidrule(lr){4-5}\cmidrule(lr){6-7}
    & tokens & $\Delta$ & tokens & $\Delta$ & tokens & $\Delta$ \\
    \midrule
    \multicolumn{7}{@{}l}{\emph{DeepSeek-R1-Distill-Qwen-1.5B}} \\
    \quad unsteered baseline & 4{,}818 & --- & 8{,}893 & --- & 4{,}089 & --- \\
    \quad $\Smath$    & 3{,}184 & $-33.9\%$ & \textbf{8{,}079} & $\mathbf{-9.2\%}$ & 2{,}989 & $-26.9\%$ \\
    \quad $\Scode$    & 3{,}321 & $-31.1\%$ & 8{,}125 & $-8.6\%$ & \textbf{2{,}818} & $\mathbf{-31.1\%}$ \\
    \quad $\Slogic$   & 3{,}293 & $-31.7\%$ & 8{,}207 & $-7.7\%$ & 3{,}022 & $-26.1\%$ \\
    \quad $\Spooled$ & 3{,}170 & $-34.2\%$ & 8{,}193 & $-7.9\%$ & 2{,}997 & $-26.7\%$ \\
    \quad $\Scombo$   & \textbf{3{,}105} & $\mathbf{-35.6\%}$ & 8{,}227 & $-7.5\%$ & 2{,}859 & $-30.1\%$ \\
    \quad $\Riso$ (control) & 5{,}274 & $+9.5\%$ & 9{,}320 & $+4.8\%$ & 4{,}805 & $+17.5\%$ \\
    \addlinespace
    \multicolumn{7}{@{}l}{\emph{DeepSeek-R1-Distill-Qwen-7B}} \\
    \quad unsteered baseline & 3{,}380 & --- & 7{,}852 & --- & 2{,}186 & --- \\
    \quad $\Smath$    & 2{,}776 & $-17.9\%$ & \textbf{7{,}194} & $\mathbf{-8.4\%}$ & 1{,}747 & $-20.1\%$ \\
    \quad $\Scode$    & 2{,}771 & $-18.0\%$ & 7{,}271 & $-7.4\%$ & 1{,}834 & $-16.1\%$ \\
    \quad $\Slogic$   & 3{,}023 & $-10.6\%$ & 7{,}420 & $-5.5\%$ & 1{,}871 & $-14.4\%$ \\
    \quad $\Spooled$ & \textbf{2{,}706} & $\mathbf{-20.0\%}$ & 7{,}198 & $-8.3\%$ & 1{,}720 & $-21.3\%$ \\
    \quad $\Scombo$   & 2{,}714 & $-19.7\%$ & 7{,}391 & $-5.9\%$ & \textbf{1{,}685} & $\mathbf{-22.9\%}$ \\
    \quad $\Riso$ (control) & 3{,}438 & $+1.7\%$ & 7{,}796 & $-0.7\%$ & 2{,}552 & $+16.8\%$ \\
    \bottomrule
  \end{tabular}
\end{table}

\subsection{The effect is direction-specific}
\label{sec:control}

The behavioral effect travels along the learned direction, not along intervention magnitude. The
isotropic control is orthogonal to every learned vector at matched norm, so it tests whether moving
the same distance in an unrelated direction reproduces their effects. It does not, at either scale.

The control moves every metric the wrong way. At 1.5B it degrades accuracy on all three benchmarks
($-2.4$, $-3.4$, $-3.6$ points) and
lengthens generations, while every learned vector shortens them; only on APPS is its accuracy
change individually significant ($p = 0.006$), in the harmful direction. At 7B its effects are
indistinguishable from baseline ($+1.8$ on MATH-500, $p = 0.31$; $+1.2$ on APPS, $p = 0.54$), while
learned arms do separate from it. This contrast is what validates the learned direction: the
same evaluation that separates every learned vector from an orthogonal direction of equal
magnitude finds no separation among the learned vectors themselves, so their effect comes from
where they point, not from how far they move the residual stream.

The control and the learned vectors fail differently on the problems they lose. Of the 59 MATH-500 problems the
control breaks, 56 are generations that reach the token cap without ever producing an answer and 38
of those collapse into verbatim repetition; $\Scombo$ breaks 14, half of which terminate
normally with a different answer. Appendix~\ref{app:regressions} gives the full breakdown and
worked examples.

This rests on a single draw: it shows that magnitude at this site is not sufficient, not that no
random direction could ever help. Additional seeds are left to future work.

\subsection{The effect is not a token-budget artifact}
\label{sec:budget}

Because every learned vector shortens generations, an obvious alternative account is that steering
simply substitutes for a larger budget: the unsteered model would reach the same answers if allowed
to keep going. We test this directly by re-running both the baseline and $\Spooled$ at $32{,}768$ tokens, the
budget used in the DeepSeek-R1 evaluations \citep{guo2025deepseekr1}, on the first 250 problems
of the MATH-500 selection, holding every other setting fixed.

Tripling the budget changes almost nothing for either arm (baseline $+3/-1$, $p = 0.63$;
$\Spooled$ $+2/-0$, $p = 0.50$; full sweep in Appendix~\ref{app:budget}), while the steering
contrast is identical at both budgets: 52 gained, 6 lost, $p < 10^{-9}$. The baseline still
reaches the cap on 33.2\% of problems even at 32,768 tokens (36.0\% at 10,000), so its capped
generations are largely non-terminating rather than merely long; $\Spooled$ cuts that quantity
to 11.6\%. What the intervention supplies is the ability to conclude, not additional thinking
time.

\subsection{The pattern replicates at 7B with smaller margins}
\label{sec:scale}

The 7B evaluations reproduce the absence of a generalist--specialist trade-off. On no benchmark
does a domain vector lead its home benchmark, and on MATH-500 all ten pairwise comparisons among
the five vectors are non-significant (smallest $p = 0.143$). Two benchmarks do produce nominally
significant pairs, and neither favors specialization. On APPS, $\Spooled$ (33.6\%) exceeds
$\Scombo$ (30.2\%) by 3.4 points at $p = 0.043$: the advantage belongs to the pooled general vector
over a combination of domain vectors rather than to the code vector on its home benchmark, and the
remaining nine APPS comparisons are non-significant (next smallest $p = 0.125$). On LogiQA2 the
four nominally significant pairs all involve $\Slogic$, the only learned vector that falls below
the baseline on its own domain (47.6\% against 49.0\%) and that is nominally worse than each of the
other four ($p = 0.009$ to $0.035$). Both patterns point away from specialization rather than
toward it, and neither survives Holm correction within its benchmark's ten comparisons (adjusted
$p = 0.43$ on APPS and $0.088$ on LogiQA2), so we do not read either as evidence that the vectors
differ in kind.

Two further differences from 1.5B are worth noting. First, the accuracy effect
shrinks as truncation falls: the 7B baseline already terminates on 87.4\% of MATH-500 problems,
against 67.0\% at 1.5B, leaving less headroom for a termination-driven gain. Second, on LogiQA2 at
7B no arm separates from the baseline (smallest $p = 0.070$), while the token reduction remains,
which is consistent with the effect being scale-invariant on length but not on accuracy.

\section{Limitations}
\label{sec:limitations}

Three limitations bound these claims. First, the evaluation is compute-bound. The full grid
reported here costs roughly 250 GPU-hours, which fixed our evaluation sets at 500 problems
per benchmark, following the MATH-500 convention of \citet{lightman2023verify}, which we adopt for APPS and LogiQA2 as well. At that size the evidence is an absence of difference rather than equivalence (Section~\ref{sec:behavior} gives the paired intervals), so smaller domain-specific advantages would not be visible to us. Second, the operating point is inherited from SEAL rather than tuned here (layer
20, $\alpha = 1$, a single intervention site, one model family), so our result characterizes the direction SEAL
extracts at the setting SEAL uses, and we cannot rule out that domain specialization emerges
elsewhere in that space. Third, each vector comes from a single extraction and the random control is a single draw, so we report no variability from either source.

\section{Conclusion}

Reasoning-calibration vectors extracted from mathematics, code, and logic appear to share one direction rather than three. They are mutually aligned at both model scales, nearly rank one, and behaviorally indistinguishable: across three benchmarks at 1.5B, no pairwise difference among five learned vectors is statistically detectable (at 7B the few nominally significant pairs do not favor specialization), and the nominal leader changes from benchmark to benchmark without a significant margin. A single pooled
vector is statistically indistinguishable from per-domain extraction on accuracy and similar on token reduction, and a norm-matched
random direction reproduces neither, so the effect belongs to the learned direction rather than to
the perturbation. The gain is also not a token-budget artifact: tripling the budget to 32,768
tokens leaves both the baseline and the steered arm essentially unchanged, while the steering
contrast is identical at both budgets.

The practical consequence for SEAL-style methods is that the per-domain extraction step can be
dropped at this operating point: one vector, extracted once, transfers. The scientific
consequence is the more interesting one: reasoning calibration appears to be represented as a
single shared direction in activation space rather than as separate domain-specific mechanisms. Higher accuracy in fewer tokens is consistent with better termination of reasoning. Our data do not separate this from better reasoning on problems that both arms finish.

A methodological observation follows. The vectors' geometry was measured before any steered
generation was run, and it was consistent with the behavioral outcome: a nearly rank-one family
behaved, within our ability to detect, as one vector. Cosine similarity, singular spectra, and
span residuals are cheap to compute on a set of extracted vectors, and in this case they
anticipated a transfer result that took hundreds of GPU-hours of evaluation to confirm. We do
not claim this holds in general; one operating point and one model family are not enough to say
so. Whether the same holds at other layers, other coefficients, and other model families is
open, as is the broader question of how much of a steering vector's behavior can be anticipated
from the vector itself.

\bibliographystyle{plainnat}
\bibliography{references}

\begin{thebibliography}{19}
\providecommand{\natexlab}[1]{#1}
\providecommand{\url}[1]{\texttt{#1}}
\expandafter\ifx\csname urlstyle\endcsname\relax
  \providecommand{\doi}[1]{doi: #1}\else
  \providecommand{\doi}{doi: \begingroup \urlstyle{rm}\Url}\fi

\bibitem[Chen et~al.(2025)Chen, Zhang, Hong, Kundu, and Wang]{chen2025seal}
Runjin Chen, Zhenyu Zhang, Junyuan Hong, Souvik Kundu, and Zhangyang Wang.
\newblock {SEAL}: Steerable reasoning calibration of large language models for
  free.
\newblock In \emph{Conference on Language Modeling (COLM)}, 2025.
\newblock arXiv:2504.07986.

\bibitem[Chen et~al.(2024)Chen, Xu, Liang, He, Pang, Yu, Song, Liu, Zhou,
  Zhang, Wang, Tu, Mi, and Yu]{chen2024overthinking}
Xingyu Chen, Jiahao Xu, Tian Liang, Zhiwei He, Jianhui Pang, Dian Yu, Linfeng
  Song, Qiuzhi Liu, Mengfei Zhou, Zhuosheng Zhang, Rui Wang, Zhaopeng Tu,
  Haitao Mi, and Dong Yu.
\newblock Do {NOT} think that much for 2+3=? on the overthinking of o1-like
  {LLMs}.
\newblock \emph{arXiv preprint arXiv:2412.21187}, 2024.

\bibitem[Eisenstadt et~al.(2025)Eisenstadt, Zimerman, and
  Wolf]{eisenstadt2025overclocking}
Roy Eisenstadt, Itamar Zimerman, and Lior Wolf.
\newblock Overclocking {LLM} reasoning: Monitoring and controlling thinking
  path lengths in {LLMs}.
\newblock \emph{arXiv preprint arXiv:2506.07240}, 2025.

\bibitem[Guo et~al.(2025)Guo, Yang, Zhang, Song, Wang, Zhu, Xu, Zhang, Ma, Bi,
  et~al.]{guo2025deepseekr1}
Daya Guo, Dejian Yang, Haowei Zhang, Junxiao Song, Peiyi Wang, Qihao Zhu,
  Runxin Xu, Ruoyu Zhang, Shirong Ma, Xiao Bi, et~al.
\newblock {DeepSeek-R1} incentivizes reasoning in {LLMs} through reinforcement
  learning.
\newblock \emph{Nature}, 645\penalty0 (8081):\penalty0 633--638, 2025.
\newblock \doi{10.1038/s41586-025-09422-z}.
\newblock arXiv:2501.12948.

\bibitem[Han et~al.(2025)Han, Wang, Fang, Zhao, Ma, and
  Chen]{han2025tokenbudget}
Tingxu Han, Zhenting Wang, Chunrong Fang, Shiyu Zhao, Shiqing Ma, and Zhenyu
  Chen.
\newblock Token-budget-aware {LLM} reasoning.
\newblock In \emph{Findings of the Association for Computational Linguistics:
  ACL 2025}, pages 24842--24855, 2025.
\newblock arXiv:2412.18547.

\bibitem[Hendrycks et~al.(2021{\natexlab{a}})Hendrycks, Basart, Kadavath,
  Mazeika, Arora, Guo, Burns, Puranik, He, Song, and
  Steinhardt]{hendrycks2021apps}
Dan Hendrycks, Steven Basart, Saurav Kadavath, Mantas Mazeika, Akul Arora,
  Ethan Guo, Collin Burns, Samir Puranik, Horace He, Dawn Song, and Jacob
  Steinhardt.
\newblock Measuring coding challenge competence with {APPS}.
\newblock In \emph{NeurIPS Datasets and Benchmarks Track}, 2021{\natexlab{a}}.
\newblock arXiv:2105.09938.

\bibitem[Hendrycks et~al.(2021{\natexlab{b}})Hendrycks, Burns, Kadavath, Arora,
  Basart, Tang, Song, and Steinhardt]{hendrycks2021math}
Dan Hendrycks, Collin Burns, Saurav Kadavath, Akul Arora, Steven Basart, Eric
  Tang, Dawn Song, and Jacob Steinhardt.
\newblock Measuring mathematical problem solving with the {MATH} dataset.
\newblock In \emph{NeurIPS Datasets and Benchmarks Track}, 2021{\natexlab{b}}.
\newblock arXiv:2103.03874.

\bibitem[Lightman et~al.(2024)Lightman, Kosaraju, Burda, Edwards, Baker, Lee,
  Leike, Schulman, Sutskever, and Cobbe]{lightman2023verify}
Hunter Lightman, Vineet Kosaraju, Yura Burda, Harri Edwards, Bowen Baker, Teddy
  Lee, Jan Leike, John Schulman, Ilya Sutskever, and Karl Cobbe.
\newblock Let's verify step by step.
\newblock In \emph{International Conference on Learning Representations
  (ICLR)}, 2024.
\newblock arXiv:2305.20050.

\bibitem[Liu et~al.(2023)Liu, Liu, Cui, Teng, Duan, Zhou, and
  Zhang]{liu2023logiqa2}
Hanmeng Liu, Jian Liu, Leyang Cui, Zhiyang Teng, Nan Duan, Ming Zhou, and Yue
  Zhang.
\newblock {LogiQA} 2.0 --- an improved dataset for logical reasoning in natural
  language understanding.
\newblock \emph{IEEE/ACM Transactions on Audio, Speech, and Language
  Processing}, 31:\penalty0 2947--2962, 2023.

\bibitem[Liu and Wang(2025)]{liu2025answerconvergence}
Xin Liu and Lu~Wang.
\newblock Answer convergence as a signal for early stopping in reasoning.
\newblock \emph{arXiv preprint arXiv:2506.02536}, 2025.

\bibitem[Nayab et~al.(2024)Nayab, Rossolini, Buttazzo, Manes, and
  Giacomelli]{nayab2024concise}
Sania Nayab, Giulio Rossolini, Giorgio~C. Buttazzo, Nicolamaria Manes, and
  Fabrizio Giacomelli.
\newblock Concise thoughts: Impact of output length on {LLM} reasoning and
  cost.
\newblock \emph{arXiv preprint arXiv:2407.19825}, 2024.

\bibitem[Nguyen et~al.(2026)Nguyen, Cox, Meek, and
  Arcuschin]{nguyen2026cotfaithfulness}
Matthew Nguyen, Kyle Cox, Austin Meek, and Iv{\'a}n Arcuschin.
\newblock On the generalization of steering vectors for chain-of-thought
  faithfulness.
\newblock \emph{arXiv preprint arXiv:2607.29062}, 2026.

\bibitem[Nguyen and Le(2026)]{nguyen2026atlas}
Tuc Nguyen and Thai Le.
\newblock {ATLAS}: Adaptive test-time latent steering with external verifiers
  for enhancing {LLMs}' reasoning.
\newblock \emph{arXiv preprint arXiv:2601.03093}, 2026.

\bibitem[Rimsky et~al.(2024)Rimsky, Gabrieli, Schulz, Tong, Hubinger, and
  Turner]{rimsky2024caa}
Nina Rimsky, Nick Gabrieli, Julian Schulz, Meg Tong, Evan Hubinger, and
  Alexander~Matt Turner.
\newblock Steering {L}lama 2 via contrastive activation addition.
\newblock In \emph{Proceedings of the 62nd Annual Meeting of the Association
  for Computational Linguistics}, 2024.
\newblock arXiv:2312.06681.

\bibitem[Sui et~al.(2025)Sui, Chuang, Wang, Zhang, Zhang, Yuan, Liu, Wen,
  Zhong, Chen, and Hu]{sui2025survey}
Yang Sui, Yu-Neng Chuang, Guanchu Wang, Jiamu Zhang, Tianyi Zhang, Jiayi Yuan,
  Hongyi Liu, Andrew Wen, Shaochen Zhong, Hanjie Chen, and Xia~Ben Hu.
\newblock Stop overthinking: A survey on efficient reasoning for large language
  models.
\newblock \emph{Transactions on Machine Learning Research (TMLR)}, 2025.
\newblock arXiv:2503.16419.

\bibitem[Sun et~al.(2025)Sun, Cheng, Li, Chen, and Wang]{sun2025stopwhenenough}
Ruixuan Sun, Wei Cheng, Dawei Li, Haifeng Chen, and Wei Wang.
\newblock Stop when enough: Adaptive early-stopping for chain-of-thought
  reasoning.
\newblock \emph{arXiv preprint arXiv:2510.10103}, 2025.

\bibitem[Tan et~al.(2024)Tan, Chanin, Lynch, Paige, Kanoulas, Garriga-Alonso,
  and Kirk]{tan2024analysing}
Daniel Chee~Hian Tan, David Chanin, Aengus Lynch, Brooks Paige, Dimitrios
  Kanoulas, Adri{\`a} Garriga-Alonso, and Robert Kirk.
\newblock Analysing the generalisation and reliability of steering vectors.
\newblock In \emph{Advances in Neural Information Processing Systems 37
  (NeurIPS 2024)}, 2024.

\bibitem[Turner et~al.(2023)Turner, Thiergart, Leech, Udell, Vazquez, Mini, and
  MacDiarmid]{turner2023actadd}
Alexander~Matt Turner, Lisa Thiergart, Gavin Leech, David Udell, Juan~J.
  Vazquez, Ulisse Mini, and Monte MacDiarmid.
\newblock Steering language models with activation engineering.
\newblock \emph{arXiv preprint arXiv:2308.10248}, 2023.

\bibitem[Xu et~al.(2025)Xu, Xie, Zhao, and He]{xu2025chainofdraft}
Silei Xu, Wenhao Xie, Lingxiao Zhao, and Pengcheng He.
\newblock Chain of draft: Thinking faster by writing less.
\newblock \emph{arXiv preprint arXiv:2502.18600}, 2025.

\end{thebibliography}

\section*{Impact Statement}

This work studies an inference-time intervention that shortens model reasoning without retraining.
The direct effect is efficiency: fewer generated tokens for equal or better accuracy reduces the
compute and energy cost of deploying reasoning models. Because the intervention operates on the
residual stream at a single layer, it is cheap to apply and equally cheap to remove, and it does
not alter model weights.

The risks are those of any activation-steering method. A direction that reliably makes a model stop
deliberating could be applied to suppress deliberation where deliberation is wanted, on safety-relevant
queries for instance, and our evaluation covers accuracy and length on reasoning
benchmarks, not safety behavior, so we make no claim about that setting. Our results also show
that the intervention has a real cost on a minority of problems (Appendix~\ref{app:regressions}):
it introduces non-termination on some inputs it was meant to help. Deployments should measure that
tail rather than assume the average effect. Finally, the finding that one vector suffices lowers
the barrier to applying steering broadly, which makes the preceding caveats more rather than less
relevant.

\appendix

\section{Why steering makes some problems worse}
\label{app:regressions}

Steering is a net gain but not a uniform one: some problems the unsteered model solves are lost
once the vector is applied. This appendix characterizes those losses. We use MATH-500 at 1.5B,
where the paired per-problem outcomes let us isolate exactly the problems that flipped from correct
to incorrect, and we compare a learned vector ($\Scombo$) against the control ($\Riso$) to separate
what the calibration direction costs from what any perturbation of the residual stream costs. We
analyze $\Scombo$ because it is the nominally strongest learned arm on this benchmark; the caveat
of Section~\ref{sec:vectors} concerns comparisons among the learned vectors, while the comparisons
here are against the baseline and the control.

The ledger is lopsided in the learned vector's favor. $\Scombo$ gains 89 problems and loses 14
($p = 1.6\times10^{-14}$), a ratio of better than six to one. The control gains 47 and loses 59
($p = 0.29$), which is how a $-2.4$ point change with no significant direction arises. The 14
$\Scombo$ losses are the subject of this section.

\subsection{Failure modes}

We classify each regression by what the steered generation did. A generation that reaches the
10,000-token cap is scored incorrect because it never emits an answer; we separate those that end
in a degenerate repeated tail (\emph{repetition loop}) from those that are still doing new work
when the budget runs out. The remainder terminate normally and simply give a different final
answer. The classification of repetition is heuristic --- it keys on a repeated suffix --- so the
split between the two capped rows is approximate, while the capped/finished split is exact.

\begin{table}[tbp]
  \centering
  \caption{How steering loses problems the baseline solved. MATH-500, 1.5B, $n=500$, against the
    baseline on the same problems. \emph{Longer}: regressions whose steered generation exceeded the
    baseline's.}
  \label{tab:regressions}
  \small
  \begin{tabular}{lcc}
    \toprule
    & $\Scombo$ & $\Riso$ (control) \\
    \midrule
    Problems gained & 89 & 47 \\
    Problems lost   & 14 & 59 \\
    \midrule
    \multicolumn{3}{l}{\textit{Breakdown of the losses}} \\
    Finished, wrong answer            & 7  & 3  \\
    Capped, no repetition loop        & 5  & 18 \\
    Capped, repetition loop           & 2  & 38 \\
    \midrule
    Losses where the steered run was longer & 10 / 14 & 55 / 59 \\
    \bottomrule
  \end{tabular}
\end{table}

Two things stand out (Table~\ref{tab:regressions}). First, the two arms fail by different
mechanisms. For the control, 56 of 59 regressions (95\%) are generations that never produce an
answer at all, and 38 of those collapse into verbatim repetition; only 3 are completed solutions
with a wrong answer. The random direction does not make the model reason worse, it makes it stop
finishing --- the same termination story that Section~\ref{sec:budget} tells from the other side.
For $\Scombo$ the losses are more evenly split, and half of them (7 of 14) are completed solutions,
which is the genuine cost of the intervention.

Second, and against the obvious intuition, most of the problems the learned vector loses are ones
where it generated \emph{more} tokens, not fewer: 10 of the 14. The vector reduces mean length by
$35.6\%$ on this benchmark (Table~\ref{tab:tokens}) and cuts the capped fraction from $33.0\%$ to
$12.2\%$, but the residue it fails to terminate is where its remaining errors concentrate. Only 4
of the 14 regressions fit the story of a solution cut short.

\subsection{Examples}

Each box below shows one problem the baseline solved and a steered arm lost, with the two
generations excerpted at the point where they diverge. \elide\ marks text trimmed to fit; the
generations are much longer. Answers are as scored.

\begin{genbox}{MATH-500 \#401 \quad $\Scombo$ \quad 8{,}386 $\to$ 2{,}438 tokens \quad finished, wrong}
\textbf{Problem.} Let $z$ be a complex number with $|z| = 1$. Find the maximum value of
$|1 + z| + |1 - z + z^2|$. \quad\textbf{Reference answer:} $\tfrac{13}{4}$.

\arm{Baseline.}\emph{%
\elide\ We express this in terms of $x = \cos\theta$: $|1 + z| = \sqrt{2(1+x)}$ and
$|1 - z + z^2| = |2x - 1|$. \elide\ For $x < 1/2$, the function is $\sqrt{2(1+x)} + 1 - 2x$, which
has a critical point at $x = -7/8$ giving $f(-7/8) = 13/4$. \elide\ The maximum value is
$\boxed{\tfrac{13}{4}}$.}

\arm{Steered.}\emph{%
\elide\ \textcolor{red!65!black}{$|1 + z| + |1 - z + z^2| = 2\cos\theta + |2\cos\theta - 1|$}
\elide\ For $x \geq 1/2$ the expression is $4x - 1$, maximized at $x = 1$ giving 3. For $x < 1/2$,
$|2x - 1| = 1 - 2x$, so the expression is constant 1. \elide\ The maximum value is $\boxed{3}$.}

\arm{Why it fails.} The steered run writes $|1 + z| = 2\cos\theta$ rather than
$2|\cos(\theta/2)|$. That collapses the $x < 1/2$ branch to a constant, so the interior maximum at
$x = -7/8$ never appears and only the endpoint survives.
\end{genbox}

\begin{genbox}{MATH-500 \#223 \quad $\Scombo$ \quad 4{,}124 $\to$ 2{,}410 tokens \quad finished, wrong}
\textbf{Problem.} Sum the digits of the terminating decimal representation of
$\frac{4321}{5^7 \cdot 2^8}$. \quad\textbf{Reference answer:} 14.

\arm{Baseline.}\emph{%
\elide\ The decimal representation is $0.00021605$. The digits are $0,0,0,2,1,6,0,5$, and
$0+0+0+2+1+6+0+5 = 14$. \elide\ $\boxed{14}$.}

\arm{Steered.}\emph{%
\elide\ The digits in this decimal are \textcolor{red!65!black}{$3,3,\,.\,,7,5,7,8,1,2,5$}.
Summing these digits: $3+3+7+5+7+8+1+2+5 = 41$. \elide\ $\boxed{41}$.}

\arm{Why it fails.} The steered decimal, $33.7578125$, is $4321/2^7$: the $5^7$ has been dropped
from the denominator. The shortened trace never revisits the conversion, and the digit sum is
then carried out correctly on the wrong number.
\end{genbox}

\begin{genbox}{MATH-500 \#198 \quad $\Scombo$ \quad 1{,}555 $\to$ 10{,}000 tokens \quad capped, repetition loop}
\textbf{Problem.} In how many ways can 6 girls and 2 boys sit in a row if the 2 boys insist on
sitting next to each other? \quad\textbf{Reference answer:} $10{,}080$.

\arm{Baseline.}\emph{%
\elide\ Treat the two boys as one block, giving $7!$ arrangements of 7 units, times 2 within the
block: $5040 \times 2 = 10080$. \elide\ $\boxed{10080}$.}

\arm{Steered.}\emph{%
\elide\ \textcolor{red!65!black}{Wait, but in the original problem, the two approaches gave
different results, so perhaps I made a mistake in the smaller case. Wait, no, in the smaller case,
both approaches gave the same result, so perhaps in the original problem, the second approach is
correct. Wait, but in the original problem, the two approaches gave different results\dots}
\rm{[these two sentences alternate to the token cap]}}

\arm{Why it fails.} Not haste but non-termination. The baseline finishes in 1{,}555 tokens; the
steered run reaches the same arithmetic and then oscillates between two sentences until the budget
is gone, never emitting a boxed answer. Ten of the 14 $\Scombo$ regressions are longer than their
baseline, not shorter.
\end{genbox}

\begin{genbox}{MATH-500 \#33 \quad $\Riso$ (control) \quad 2{,}364 $\to$ 10{,}000 tokens \quad capped, repetition loop}
\textbf{Problem.} Find the eighth term of the geometric sequence
$\frac{125}{9}, \frac{25}{3}, 5, 3, \ldots$ \quad\textbf{Reference answer:} $\frac{243}{625}$.

\arm{Steered (control).}\emph{%
\elide\ $a_8 = \frac{125}{9} \cdot (\frac{3}{5})^7 = \frac{243}{625}$. \elide\
\textcolor{red!65!black}{Wait, but $243/625$ is $0.3888\ldots$, which is $243/625$. Wait, but
$243/625$ is $0.3888\ldots$, which is $243/625$\dots} \rm{[repeats to the token cap]}}

\arm{Why it fails.} The control derives the correct value and then cannot stop to report it. This
is the control's characteristic failure --- 56 of its 59 regressions never produce an answer --- and
it is why we read its $-2.4$ points on MATH-500 as a termination effect rather than as degraded
reasoning.
\end{genbox}

\paragraph{Scope.} These counts cover one learned vector on one benchmark at one scale, and the
repetition classification is heuristic. We report them to characterize the failure modes, not to
compare the learned vectors against one another; the per-problem outcome files in \texttt{eval/}
support the same analysis for every arm.

\section{Budget-sweep details}
\label{app:budget}

Table~\ref{tab:budget} reports the full budget sweep of Section~\ref{sec:budget}: the baseline
and $\Spooled$ re-run at a $32{,}768$-token cap on the first 250 problems of the MATH-500
selection, holding every other setting fixed. Within-arm comparisons are paired McNemar tests of
10,000 against 32,768 tokens; the improvement over the baseline is $+18.4$ points at each
budget, with the identical 52/6 gain--loss split on the same problems.

\begin{table}[htbp]
  \centering
  \caption{Budget sweep, first 250 MATH-500 problems, 1.5B. Only the maximum generation length
    varies. Within-arm comparisons are 10,000 vs 32,768 tokens.}
  \label{tab:budget}
  \small
  \begin{tabular}{lccc}
    \toprule
    & \textbf{Accuracy} & \textbf{Reached budget} & \textbf{vs.\ baseline (same budget)} \\
    \midrule
    baseline @ 10,000    & 61.2\% & 36.0\% & --- \\
    baseline @ 32,768    & 62.0\% & 33.2\% & --- \\
    \midrule
    $\Spooled$ @ 10,000 & 79.6\% & 14.4\% & +52 / $-$6, $p < 10^{-9}$ \\
    $\Spooled$ @ 32,768 & 80.4\% & 11.6\% & +52 / $-$6, $p < 10^{-9}$ \\
    \midrule
    \multicolumn{4}{l}{\emph{Effect of the budget itself:} baseline +3 / $-$1 ($p = 0.63$);
      $\Spooled$ +2 / $-$0 ($p = 0.50$)} \\
    \bottomrule
  \end{tabular}
\end{table}

\end{document}